\documentclass[11pt,a4paper]{article}
\usepackage[T1]{fontenc}
\usepackage[utf8]{inputenc}
\usepackage{lmodern}
\usepackage[margin=2.4cm]{geometry}
\usepackage{amsmath,amssymb,bm}
\usepackage{booktabs,tabularx,multirow}
\usepackage{graphicx}
\usepackage{xcolor}
\usepackage[numbers,sort&compress]{natbib}
\usepackage[hidelinks]{hyperref}
\usepackage{newunicodechar}
\newunicodechar{ʻ}{\textquoteleft}

\newcommand{\sdp}{\sigma_{\mathrm{dp}}}
\newcommand{\E}{\mathbb{E}}
\newcommand{\N}{\mathcal{N}}
\DeclareMathOperator*{\argmax}{arg\,max}

\DeclareMathOperator{\lev}{lev}
\DeclareMathOperator{\sgn}{sgn}
\title{Low-Latency Uzbek Speech Synthesis in the 2026 Latin Alphabet:\\
VITS Trained on a Punctuation-Free, Pause-Segmented Corpus and Its Deployment for Telephony}
\author{Ilyos Khujayarov\thanks{Tashkent University of Information Technologies named after Muhammad al-Khwarizmi,
Tashkent, Uzbekistan. Corresponding author, e-mail: i.khujayorov@tuit.uz. ORCID: 0000-0002-0573-6303.}
\and Mannon Ochilov\thanks{Tashkent University of Information Technologies named after Muhammad al-Khwarizmi,
Tashkent, Uzbekistan. E-mail: ochilov.mannon@tuit.uz. ORCID: 0000-0002-8330-0855.}
\and Malika Abdullaeva\thanks{Department for the Development of Artificial Intelligence Technologies, Ministry of Digital Technologies of the Republic of Uzbekistan, Tashkent, Uzbekistan.
E-mail: m.abdullayeva@tuit.uz. ORCID: 0000-0002-8693-4191.}
\and Muhammadjon Musaev\thanks{Tashkent University of Information Technologies named after Muhammad al-Khwarizmi,
Tashkent, Uzbekistan. E-mail: mm.musaev@rambler.ru. ORCID: 0000-0002-9355-0954.}}
\date{}

\begin{document}
\maketitle

\begin{abstract}
Commercial voice services in Uzbek need speech synthesis that is intelligible, fast enough for telephony, free of
non-commercial licence restrictions, and ready for the Latin alphabet adopted in 2026, which replaces the digraphs
o\textquoteleft, g\textquoteleft, sh and ch by \"o, \u{g}, \c{s} and \c{c}. We train VITS from scratch on a proprietary
single-speaker corpus of 25.67~h whose text was read without punctuation and whose audio is segmented at pauses, using
the new letters directly as input units. We formalise the orthographic conversion, the corpus partition by text group,
a spoken-form normaliser whose rewrite cascade and pause function produce phrases that match the segmentation of the
training data, and a serving model in which deterministic synthesis enables phrase caching. Evaluated with an Uzbek
speech recogniser on 200 held-out sentences, the 600k-step model reaches a character error rate of 0.44\% and a word
error rate of 3.06\%, against 0.46\% and 3.10\% for the recordings; the paired bootstrap difference in WER is
$-0.04$ [$-0.96$, $+0.92$] points. Intelligibility saturates after 400k steps, and deterministic durations lower the WER
by 0.52 points (not significant). On an RTX~5090 the first audio chunk is ready after a median of 13.4~ms
(real-time factor 0.010); one server process delivers 91--121~s of speech per second. The system is integrated with the
FreeSWITCH telephony platform through a two-level cache.
\end{abstract}


% =====================================================================
\section{Introduction}
Neural text-to-speech (TTS) has reached a quality at which synthetic speech can replace recorded prompts in call centres,
interactive voice response and voice assistants \cite{tan2021survey}. For Uzbek, spoken by more than 30 million people,
three practical obstacles remain. First, the openly available models that read Uzbek, the multilingual MMS-TTS
\cite{pratap2024mms} and the fine-tuned F5-TTS of our earlier work \cite{chen2024f5tts,own2026paiml,own2026access},
are released under non-commercial licences. Second, a telephone dialogue tolerates little delay, and prompts contain
phone numbers, amounts, dates and abbreviations that a TTS front-end must expand. Third, Law O\textquoteright RQ-1184
\cite{uzlaw2026alphabet}, which enters into force on 22 April 2027, changes the Latin alphabet: o\textquoteleft{} becomes
\"o, g\textquoteleft{} becomes \u{g}, sh becomes \c{s} and ch becomes \c{c}, while ng is no longer a letter and the
apostrophe (tutuq) remains. Every Uzbek TTS model we are aware of was trained on the old Latin or the Cyrillic script.

In our earlier study on the FeruzaSpeech corpus \cite{povey2024feruzaspeech,own2026access}, VITS
\cite{kim2021vits} trained from scratch on 30~h stayed significantly less intelligible than the recordings
($\Delta$WER $+1.94$ [$+0.99$, $+2.91$] points). Here we use an organisation-owned voice whose corpus has two unusual
properties: the text was read without punctuation, and the recordings were cut at pauses into short phrases. We ask
whether such a corpus, converted to the new alphabet, suffices to train a VITS model that is as intelligible as its own
recordings, and how to build a front-end and a serving system around it that meet telephony latency.

\noindent Our contributions are:
\begin{enumerate}
\item A formal pipeline for converting a punctuation-free, pause-segmented corpus to the 2026 alphabet and partitioning
it by text group (Section~\ref{sec:data}).
\item A VITS model that uses the new letters as input units and reaches the intelligibility of the recordings
(Sections~\ref{sec:model}, \ref{sec:results}).
\item A spoken-form normaliser for Uzbek, formalised as an ordered rewrite cascade with morphophonological suffix
attachment and a pause function that matches the training segmentation (Section~\ref{sec:norm}).
\item A serving model with deterministic synthesis, phrase-level caching and telephony output, with measured latency and
throughput and an analytical capacity estimate (Sections~\ref{sec:serve}, \ref{sec:latency}).
\end{enumerate}

% =====================================================================
\section{Related Work}
\textbf{Architectures.} Two-stage systems such as Tacotron~2 \cite{shen2018tacotron2} and FastSpeech~2
\cite{ren2021fastspeech2} predict spectrograms that a vocoder such as HiFi-GAN \cite{kong2020hifigan} converts to
waveforms. Glow-TTS \cite{kim2020glowtts} introduced monotonic alignment search (MAS), and VITS \cite{kim2021vits}
combined it with a variational autoencoder \cite{kingma2014vae}, normalising flows \cite{rezende2015flows} and
adversarial training into a single end-to-end model; VITS2 \cite{kong2023vits2}, StyleTTS~2 \cite{li2023styletts2} and
Matcha-TTS \cite{mehta2024matcha} followed. Large zero-shot models such as XTTS \cite{casanova2024xtts} and F5-TTS
\cite{chen2024f5tts} require far more computation per second of audio.

\textbf{Low-resource TTS.} Data requirements have been studied through semi-supervised pre-training
\cite{chung2019semisupervised} and low-resource training schemes \cite{xu2020lrspeech}. For Turkic languages,
KazakhTTS \cite{mussakhojayeva2021kazakhtts,mussakhojayeva2022kazakhtts2} and TurkicTTS \cite{yeshpanov2023turkic}
trained end-to-end models on tens of hours.

\textbf{Uzbek speech technology.} Corpora include the Uzbek Speech Corpus \cite{musaev2021usc} and FeruzaSpeech
\cite{povey2024feruzaspeech}. Uzbek ASR has advanced with \cite{mukhamadiyev2022asr,mukhamadiyev2023lm,kotib2025stt},
and synthesis has been studied with deep learning \cite{abdullaeva2022synthesis}, with MMS-TTS
\cite{pratap2024mms}, and in our comparison of fine-tuning and training from scratch \cite{own2026paiml,own2026access}.

\textbf{Text normalisation.} Converting non-standard words into their spoken form is a classical TTS front-end task
\cite{sproat2001nsw,zhang2019textnorm}. Uzbek is agglutinative: numbers carry case and plural suffixes that assimilate
to the final consonant of the numeral, which a rule set must model explicitly.

% =====================================================================
\section{Data and Orthography}
\label{sec:data}
This section describes the speech corpus, the mapping of its transcripts to the 2026 Latin alphabet, and the filtering and text-group partition that produce the training, validation and test sets.

\subsection{Corpus}
The corpus consists of $|\mathcal{D}| = 12{,}995$ segments (25.93~h, 22.05~kHz, mono, 16~bit) of one speaker reading
592 texts. Each text was read without punctuation and cut at pauses into 10--44 segments, so segments contain almost no
internal pauses. The transcripts are lower-case old Latin without punctuation or digits; 109 contain mojibake
(UTF-8 decoded as cp1251) and 27 contain Cyrillic homoglyphs inside Latin words. The median peak amplitude is 0.28 and
the estimated SNR about 21.7~dB.

\subsection{Orthographic mapping}
Let $\Sigma_{\mathrm{in}}$ be the set of input characters (Cyrillic, old and new Latin, apostrophe variants) and
$V = \{\texttt{a},\dots,\texttt{z},\text{\"o},\text{\u{g}},\text{\c{s}},\text{\c{c}},\texttt{'}\}$ the model vocabulary
($|V| = 31$, plus the space). The conversion
\begin{equation}
\phi = \phi_{\mathrm{lat}} \circ \phi_{\mathrm{cyr}} \circ \phi_{\mathrm{moj}} : \Sigma_{\mathrm{in}}^{*} \to (V \cup \{\text{\textvisiblespace}\})^{*}
\label{eq:phi}
\end{equation}
first repairs mojibake ($\phi_{\mathrm{moj}}$), then transliterates Cyrillic letters context-dependently
($\phi_{\mathrm{cyr}}$; e.g.\ \textit{e} $\mapsto$ \textit{ye} word-initially and after vowels), and finally applies
the ordered rewrite system $\phi_{\mathrm{lat}} = r_5 \circ r_4 \circ r_3 \circ r_2 \circ r_1 \circ r_0$, with
$\alpha$ denoting any apostrophe variant:
\begin{equation}
\begin{aligned}
&r_0: \texttt{s}\,\alpha\,\texttt{h} \to \texttt{s}\,\#\,\texttt{h}, \quad
r_1: \texttt{o}\,\alpha \to \text{\"o}, \quad r_2: \texttt{g}\,\alpha \to \text{\u{g}}, \\
&r_3: \texttt{sh} \to \text{\c{s}}, \quad r_4: \texttt{ch} \to \text{\c{c}}, \quad
r_5: \#\to\varepsilon,\ \alpha \to \texttt{'} .
\end{aligned}
\label{eq:rules}
\end{equation}
The marker $\#$ protects the sequence \textit{s'h}, which denotes two sounds (\textit{Is'hoq}), from $r_3$. Case is
preserved by all rules.

\subsection{Filtering and partition}
Each segment $i$ has duration $d_i$, transcript $x_i$ and text group $g_i$ (the text it was cut from). Audio is
peak-normalised to $-3$~dBFS and padded with 0.1~s of silence. A segment is kept if
\begin{equation}
i \in \mathcal{K} \iff 1 \le d_i \le 20~\mathrm{s} \;\wedge\; 9 \le |x_i|/d_i \le 21~\mathrm{chars/s} \;\wedge\;
c_i = 0,
\label{eq:filter}
\end{equation}
where $c_i$ indicates flat-top clipping. An SNR filter was disabled: with almost no pauses inside a segment, the noise
floor could not be estimated and the filter rejected nearly all data. The groups are partitioned,
$\mathcal{G} = \mathcal{G}_{\mathrm{tr}} \sqcup \mathcal{G}_{\mathrm{val}} \sqcup \mathcal{G}_{\mathrm{te}}$, and
$\mathcal{D}_s = \{ i \in \mathcal{K} : g_i \in \mathcal{G}_s \}$, so that no text contributes to two subsets.
Table~\ref{tab:split} gives the result.

\begin{table}[t]
\centering
\caption{Partition of the corpus by text group.}
\label{tab:split}
\begin{tabular}{lrrl}
\toprule
Subset & Segments & Texts & Duration \\
\midrule
Training & 12,594 & 580 & 25.67 h \\
Validation & 20 & -- & -- \\
Test & 200 & 11 & 24.3 min (mean 7.29 s, 12.6 words) \\
\bottomrule
\end{tabular}
\end{table}

% =====================================================================
\section{Model}
\label{sec:model}
This section summarises the VITS model and its training objective, the inference settings used in the experiments, and the configuration of the trained model.

\subsection{VITS}
VITS \cite{kim2021vits} is a conditional variational autoencoder over a latent sequence $z$ of the waveform $y$ given
the text $c = \phi(x)$. It maximises the evidence lower bound
\begin{equation}
\log p_\theta(y \mid c) \;\ge\; \E_{q_\varphi(z \mid y)}\big[\log p_\theta(y \mid z)\big]
- D_{\mathrm{KL}}\big(q_\varphi(z \mid y)\,\big\|\,p_\theta(z \mid c)\big).
\label{eq:elbo}
\end{equation}
The posterior encoder $q_\varphi$, a WaveNet-style network \cite{oord2016wavenet}, reads the linear spectrogram of $y$.
The prior is a Gaussian whose parameters come from a Transformer text encoder \cite{vaswani2017attention}, made more
expressive by a flow $f_\theta$ of affine coupling layers \cite{dinh2017realnvp}; VITS uses mean-only
couplings, which are volume-preserving, so the Jacobian determinant below equals one:
\begin{equation}
p_\theta(z \mid c, A) = \N\big(f_\theta(z);\, \mu_\theta(c, A),\, \sigma_\theta(c, A)\big)
\left|\det \frac{\partial f_\theta(z)}{\partial z}\right| ,
\label{eq:prior}
\end{equation}
where the hard alignment $A$ assigns each latent frame $j$ to a text position $A(j)$. Monotonic alignment search
\cite{kim2020glowtts} finds the most likely monotonic, surjective alignment by dynamic programming,
\begin{equation}
\begin{gathered}
A^{*} = \argmax_{A} \sum_{j} \log \N\big(f_\theta(z_j); \mu_{A(j)}, \sigma_{A(j)}\big),\\
Q_{i,j} = \max\big(Q_{i-1,\,j-1},\, Q_{i,\,j-1}\big) + \log \N\big(f_\theta(z_j);\, \mu_i,\, \sigma_i\big),
\end{gathered}
\label{eq:mas}
\end{equation}
and yields the durations $d_i = \sum_j \mathbb{1}[A^{*}(j) = i]$. A stochastic duration predictor (SDP), a flow of
neural spline transformations \cite{durkan2019nsf} over $\log d$, is trained with a variational bound on
$\log p_\theta(d \mid c)$, which forms $L_{\mathrm{dur}}$.

The decoder $G$ is a HiFi-GAN generator \cite{kong2020hifigan} applied to a random slice of $z$. With multi-period and
multi-scale discriminators $D$ and least-squares adversarial objectives \cite{mao2017lsgan},
\begin{align}
L_{\mathrm{adv}}(D) &= \E\big[(D(y)-1)^2 + D(G(z))^2\big], \qquad
L_{\mathrm{adv}}(G) = \E\big[(D(G(z))-1)^2\big], \label{eq:adv}\\
L_{\mathrm{fm}}(G) &= \E\Big[\textstyle\sum_{l=1}^{T} \tfrac{1}{N_l}\,\big\|D^{l}(y) - D^{l}(G(z))\big\|_1\Big],
\label{eq:fm}
\end{align}
where $D^{l}$ is the $l$-th of $T$ feature maps with $N_l$ elements. The generator minimises
\begin{equation}
L_G = \lambda_{\mathrm{mel}}\,\big\|M(y) - M(G(z))\big\|_1 + L_{\mathrm{KL}} + L_{\mathrm{dur}} + L_{\mathrm{adv}}(G) +
\lambda_{\mathrm{fm}} L_{\mathrm{fm}}(G),
\label{eq:loss}
\end{equation}
with the 80-band mel spectrogram $M(\cdot)$, $\lambda_{\mathrm{mel}} = 45$ and $\lambda_{\mathrm{fm}} = 1$.

\textbf{Inference.} The SDP is sampled in reverse with noise scale $\sdp$; durations are scaled by
$\lambda_\ell = 1/v$ for a speaking-rate factor $v$; the prior is sampled with temperature $\tau$ and inverted through
the flow:
\begin{equation}
\hat d_i = \big\lceil \lambda_\ell \exp\!\big(h_\theta^{-1}(\sdp\,\varepsilon_d;\, c)_i\big) \big\rceil,
\quad z_p = \mu_\theta + \tau\,\sigma_\theta \odot \varepsilon,
\quad \hat y = G\big(f_\theta^{-1}(z_p)\big),
\quad \varepsilon_d, \varepsilon \sim \N(0, I).
\label{eq:infer}
\end{equation}
We use $\tau = 0.667$. With $\sdp = 0$ the durations are deterministic, and with a fixed random seed $s$ the whole map
$\hat y = S_s(c, v)$ is a function of its inputs, a property the serving system exploits (Section~\ref{sec:serve}).

\subsection{Configuration}
We use the Coqui TTS implementation \cite{coquitts} (version 0.28). Characters are the input units without
phonemisation, because Uzbek Latin orthography is close to phonemic; a blank token is interleaved between characters.
Table~\ref{tab:hparams} lists the hyperparameters. Training uses AdamW \cite{loshchilov2019adamw}
($\beta = (0.8, 0.99)$, $\epsilon = 10^{-9}$, weight decay 0.01) for generator and discriminator with learning rate
$\eta_e = \eta_0 \gamma^{e}$, $\eta_0 = 2\cdot10^{-4}$, $\gamma = 0.999875$ per epoch $e$; gradients are clipped at
1000. Batches hold 32 segments of 0.5--20.5~s (about 393 steps per epoch); training runs for 600k steps
($\approx$1,528 epochs) in bf16 on one NVIDIA RTX~5090 (32~GB). Checkpoints are kept every 50k steps and backed up every
5k steps; after power failures, training resumed from the last checkpoint that could be read. Training took 37.8~h of
GPU time, excluding two power failures (median step time 0.19~s).

\begin{table}[t]
\centering
\caption{VITS hyperparameters (Coqui TTS 0.28 defaults unless stated).}
\label{tab:hparams}
\footnotesize
\setlength{\tabcolsep}{4pt}
\begin{tabular}{@{}lll@{}}
\toprule
Block & Parameter & Value \\
\midrule
Text encoder & hidden / FFN size; layers; heads; kernel; dropout & 192 / 768; 6; 2; 3; 0.1 \\
Posterior encoder & input bins; hidden; WaveNet layers; kernel; dilation & 513; 192; 16; 5; 1 \\
Flow & coupling blocks; layers per block; kernel & 4; 4; 5 \\
SDP & hidden; kernel; dropout; flows & 192; 3; 0.5; 4 \\
HiFi-GAN decoder & upsampling rates (total); kernels; initial channels & 8, 8, 2, 2 (256); 16, 16, 4, 4; 512 \\
 & ResBlock type; kernels; dilations & 1; 3, 7, 11; (1, 3, 5) $\times$ 3 \\
Discriminators & MPD periods; MSD & 2, 3, 5, 7, 11; 1 \\
Training slice & frames (samples) & 32 (8,192) \\
Audio & sample rate; FFT / window / hop; mel bands & 22,050 Hz; 1024 / 1024 / 256; 80 \\
Parameters$^{a}$ & generator (at inference); discriminators & 36.3 M (29.1 M); 46.7 M \\
\bottomrule
\multicolumn{3}{l}{\footnotesize $^{a}$ Counted for the same architecture trained on FeruzaSpeech; the vocabulary here
differs by three symbols.}
\end{tabular}
\end{table}

% =====================================================================
\section{Spoken-Form Normaliser}
\label{sec:norm}
The model reads only the letters of $V$ and was trained on punctuation-free, pause-delimited phrases. The normaliser
therefore maps a written prompt to a sequence of phrases and pauses,
\begin{equation}
\mathcal{N}: \Sigma_{\mathrm{in}}^{*} \to \big(V^{+} \times \mathbb{R}_{\ge 0}\big)^{K}, \qquad
\mathcal{N}(x) = \big((p_1, \pi_1), \dots, (p_K, \pi_K)\big),
\label{eq:norm}
\end{equation}
and each phrase $p_k$ is synthesised separately and followed by a pause of $\pi_k$ seconds.

\textbf{Rewrite cascade.} After $x^{(0)} = \phi(x)$, an ordered cascade $x^{(k)} = R_k(x^{(k-1)})$, $k = 1, \dots, m$,
is applied. The order resolves conflicts between patterns: structured tokens are rewritten before generic numbers, so
that a phone number is not read as an amount. The order is: abbreviations; e-mail and web addresses; USSD codes;
phone numbers; card numbers; dates; times and time ranges; amounts with currency; percentages; digit grouping; decimals;
numeric ranges; numbers with suffixes; remaining numbers; Roman numerals; acronyms and a pronunciation lexicon; letters
outside $V$.

\textbf{Domain-specific reading.} Let $\nu(n)$ be the cardinal and $\omega(n)$ the ordinal reading of $n$. A digit string
$\delta$ is read as
\begin{equation}
\rho(\delta) = \begin{cases}
\text{digit by digit}, & \delta_1 = 0 \wedge |\delta| \le 6, \text{ or after \textit{kod}, \textit{PIN}},\\
\nu(\delta_{1:2}) \cdot \nu(\delta_{3:5}) \cdot \nu(\delta_{6:7}) \cdot \nu(\delta_{8:9}), & \text{phone, } |\delta| = 9,\\
\text{groups of three}, & |\delta| \ge 7 \ \text{(order number)},\\
\nu(\delta), & \text{otherwise},
\end{cases}
\label{eq:digits}
\end{equation}
where $\cdot$ marks a short group pause. A numeral followed by a hyphen and a noun is read as an ordinal
($\textit{5-uy} \mapsto \omega(5)\,\textit{uy}$), and Roman numerals before a fixed list of nouns (\textit{asr},
\textit{bob}, \textit{bo\textquoteleft lim}, \dots) are read as ordinals.

\textbf{Suffix attachment.} A case or plural suffix $s$ written after a number, with or without a hyphen or space, is
attached to the last word $w$ of its reading with consonant assimilation:
\begin{equation}
\mathrm{att}(w, s) = \begin{cases}
w \,\|\, \texttt{qa}\,s_{3:}, & s_{1:2} = \texttt{ga} \wedge w_{|w|} = \texttt{q},\\
w \,\|\, \texttt{ka}\,s_{3:}, & s_{1:2} = \texttt{ga} \wedge w_{|w|} = \texttt{k},\\
w \,\|\, s, & \text{otherwise},
\end{cases}
\label{eq:suffix}
\end{equation}
e.g.\ \textit{qirq} + \textit{ga} $\mapsto$ \textit{qirqqa}, \textit{ellik} + \textit{gacha} $\mapsto$
\textit{ellikkacha}.

\textbf{Phrases and pauses.} The text is split at separators $\varsigma$, and each phrase receives the pause
\begin{equation}
\pi(\varsigma) = \kappa \cdot \begin{cases}
0.40~\mathrm{s}, & \varsigma \in \{\texttt{.}, \texttt{!}, \texttt{?}, \dots, \text{line break}\},\\
0.30~\mathrm{s}, & \varsigma \in \{\texttt{;}, \texttt{:}\},\\
0.20~\mathrm{s}, & \varsigma \in \{\texttt{,}, \text{dash}, \text{brackets}, \text{quotes}\},\\
0.12~\mathrm{s}, & \text{group separator inside a number},
\end{cases}
\label{eq:pause}
\end{equation}
with a user-controlled scale $\kappa$. A phrase longer than $L_{\max} = 180$ characters is split at the conjunction
(\textit{va, lekin, ammo, biroq, chunki, agar, yoki, ham}) closest to its middle, or at the middle word boundary if none
exists. Because the model learned phrases of the same kind, this segmentation brings synthesis close to the training
conditions.

% =====================================================================
\section{Serving System}
\label{sec:serve}
\textbf{Phrase-level synthesis and caching.} The engine loads the model once and warms it up. For a request $x$ with
$\mathcal{N}(x) = ((p_k, \pi_k))_{k=1}^{K}$, phrases are synthesised in order and streamed as soon as each is ready.
Because $S_s$ is deterministic for $\sdp = 0$ and a fixed seed, an LRU cache $\mathcal{C}$ with key $(p_k, v)$ and
capacity 2,000 phrases returns identical audio for repeated phrases. Output is resampled from 22.05 to 8 or 16~kHz with
a polyphase filter and encoded as 16-bit PCM or G.711 $\mu$-law \cite{itu1988g711}, the piecewise-linear approximation
of
\begin{equation}
F(u) = \sgn(u)\,\frac{\ln(1 + \mu |u|)}{\ln(1 + \mu)}, \qquad \mu = 255 .
\label{eq:mulaw}
\end{equation}

\textbf{Latency model.} Let $t_{\mathrm{n}}$ be the normalisation time, $t_{\mathrm{s}}(p) \approx \rho\, D(p) + t_0$ the
synthesis time of phrase $p$ with audio duration $D(p)$, real-time factor $\rho$ and per-call overhead $t_0$, and
$t_{\mathrm{h}}$ the time of a cache hit. With cache-hit indicators $h_k$, the time to the first audio chunk and the
total time are
\begin{equation}
\begin{aligned}
\mathrm{TTFA} &= t_{\mathrm{n}} + (1 - h_1)\, t_{\mathrm{s}}(p_1) + h_1 t_{\mathrm{h}},\\
T_{\mathrm{tot}} &= t_{\mathrm{n}} + \sum_{k=1}^{K} \big[(1 - h_k)\, t_{\mathrm{s}}(p_k) + h_k t_{\mathrm{h}}\big].
\end{aligned}
\label{eq:latency}
\end{equation}
Streaming thus makes the first-chunk delay depend only on the first phrase, not on the length of the prompt.

\textbf{Throughput and capacity.} A single model serves phrases one at a time. With $n$ clients that send a new request
as soon as the previous one is answered (zero think time), the interactive response time law \cite{lazowska1984qsp},
a consequence of Little's law \cite{little1961}, relates throughput $X(n)$ and mean response time:
\begin{equation}
\bar R(n) = \frac{n}{X(n)} .
\label{eq:irtl}
\end{equation}
If the server produces at most $C$ seconds of audio per second and each of $N$ concurrent calls requires synthetic speech
for a fraction $a \in (0, 1]$ of the time, the utilisation is
\begin{equation}
U = \frac{N\,a}{C} \le \frac{N}{C},
\label{eq:util}
\end{equation}
which bounds the load even in the worst case $a = 1$.

\begin{figure}[t]
\centering
\includegraphics[width=0.92\linewidth]{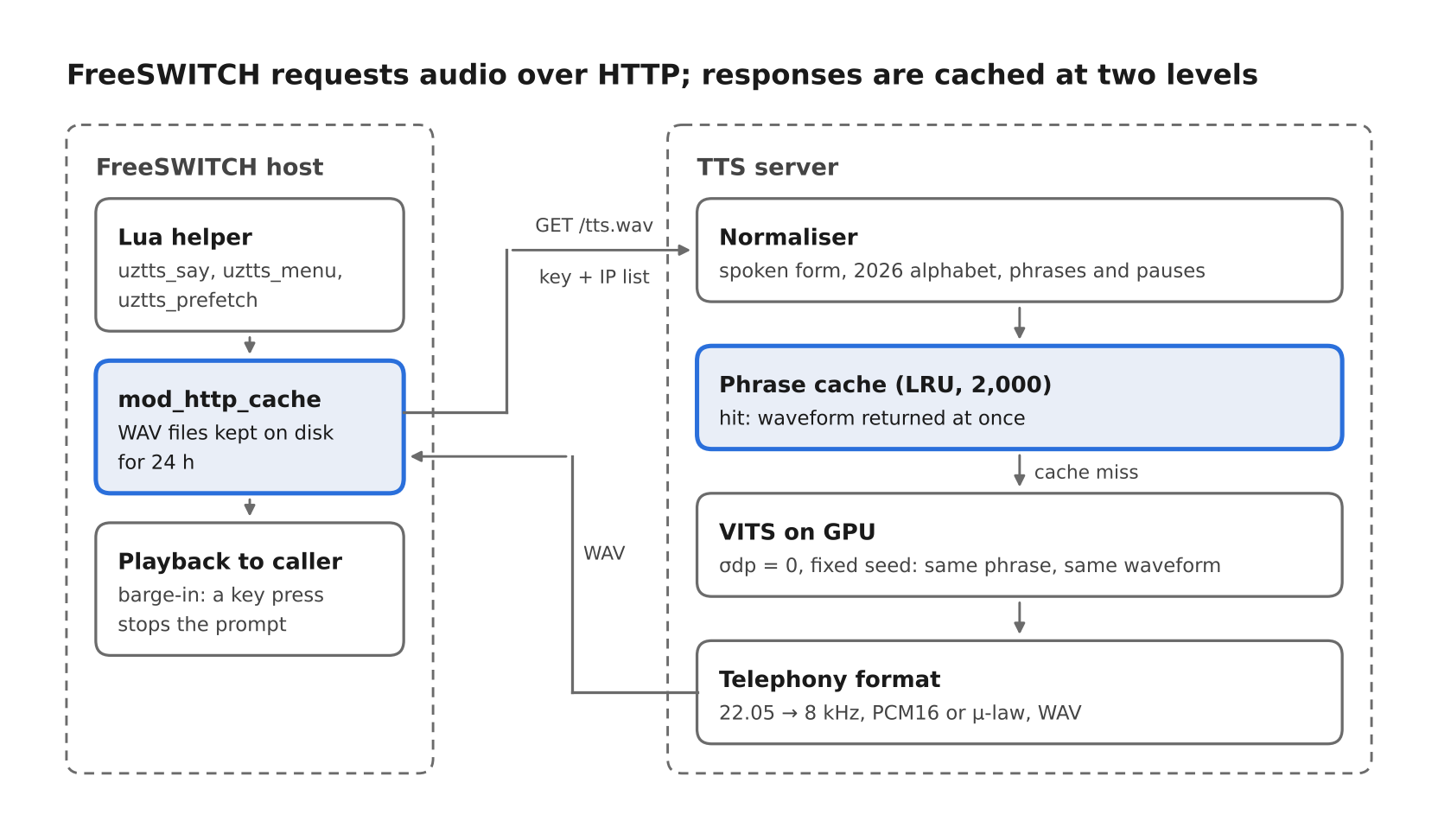}
\caption{Serving architecture: phrase cache on the TTS server and file cache in FreeSWITCH.}
\label{fig:system}
\end{figure}

\textbf{Telephony integration.} FreeSWITCH \cite{freeswitch} fetches the prompt with an HTTP request to \texttt{/tts.wav} through
\texttt{mod\_http\_cache}, which stores the WAV file on disk for 24~h, so that a repeated prompt never reaches the
TTS server. A Lua helper offers speaking, menus with barge-in and prefetching of the next prompt. The module infers the
file type by scanning the URL backwards for an extension; a dot or slash inside the query would break this, so all
characters except letters and digits are percent-encoded. The server is protected by an API key and an IP allow-list
(Fig.~\ref{fig:system}).

% =====================================================================
\section{Evaluation Protocol}
All checkpoints and the recordings are evaluated on the 200 test segments. Intelligibility is measured with the Uzbek
recogniser \texttt{Kotib/uzbek\_stt\_v1} \cite{kotib2025stt}, a Whisper-medium model \cite{radford2023whisper}
fine-tuned on about 1,600~h of Uzbek. The model synthesises from the new-alphabet text, while the recogniser outputs
old Latin; references are therefore taken in old Latin. References $r_i$ and hypotheses $h_i$ are normalised identically
(transliteration, number expansion, lower-casing, removal of punctuation and apostrophes), and error rates are computed
at corpus level:
\begin{equation}
\mathrm{CER} = \frac{\sum_{i} \lev_{\mathrm{c}}(r_i, h_i)}{\sum_i |r_i|_{\mathrm{c}}}, \qquad
\mathrm{WER} = \frac{\sum_{i} \lev_{\mathrm{w}}(r_i, h_i)}{\sum_i |r_i|_{\mathrm{w}}},
\label{eq:cer}
\end{equation}
with the Levenshtein distance over characters (without spaces) and words. Confidence intervals use $B = 2000$ bootstrap
resamples $I^{*(b)}$ of the test utterances \cite{efron1993bootstrap,bisani2004bootstrap}; for systems $\mathcal{A}$ and
$\mathcal{B}$ on the same resample,
\begin{equation}
\begin{aligned}
\Delta^{(b)} &= M_{\mathcal{A}}\big(I^{*(b)}\big) - M_{\mathcal{B}}\big(I^{*(b)}\big),\\
\mathrm{CI}_{95} &= \big[Q_{0.025}(\Delta^{(b)}),\; Q_{0.975}(\Delta^{(b)})\big],
\end{aligned}
\label{eq:boot}
\end{equation}
and a difference is significant if the interval excludes zero. Speaker similarity is the cosine similarity
$\mathrm{SIM} = \cos\big(e(\hat y_i), e(y_i)\big)$ of WavLM x-vectors $e$ \cite{chen2022wavlm}, predicted naturalness
is UTMOS \cite{saeki2022utmos}, and the real-time factor (RTF) is the ratio of synthesis time to audio duration. The default silence
trimming of the toolkit, which cuts the waveform at the first pause of 0.8~s or longer \cite{own2026access}, is disabled.

% =====================================================================
\section{Results}
\label{sec:results}
This section reports, in turn, the intelligibility of the checkpoints and of the final model, the behaviour of the normaliser, and the latency and throughput of the serving system.

\subsection{Intelligibility}
\begin{figure}[t]
\centering
\includegraphics[width=\linewidth]{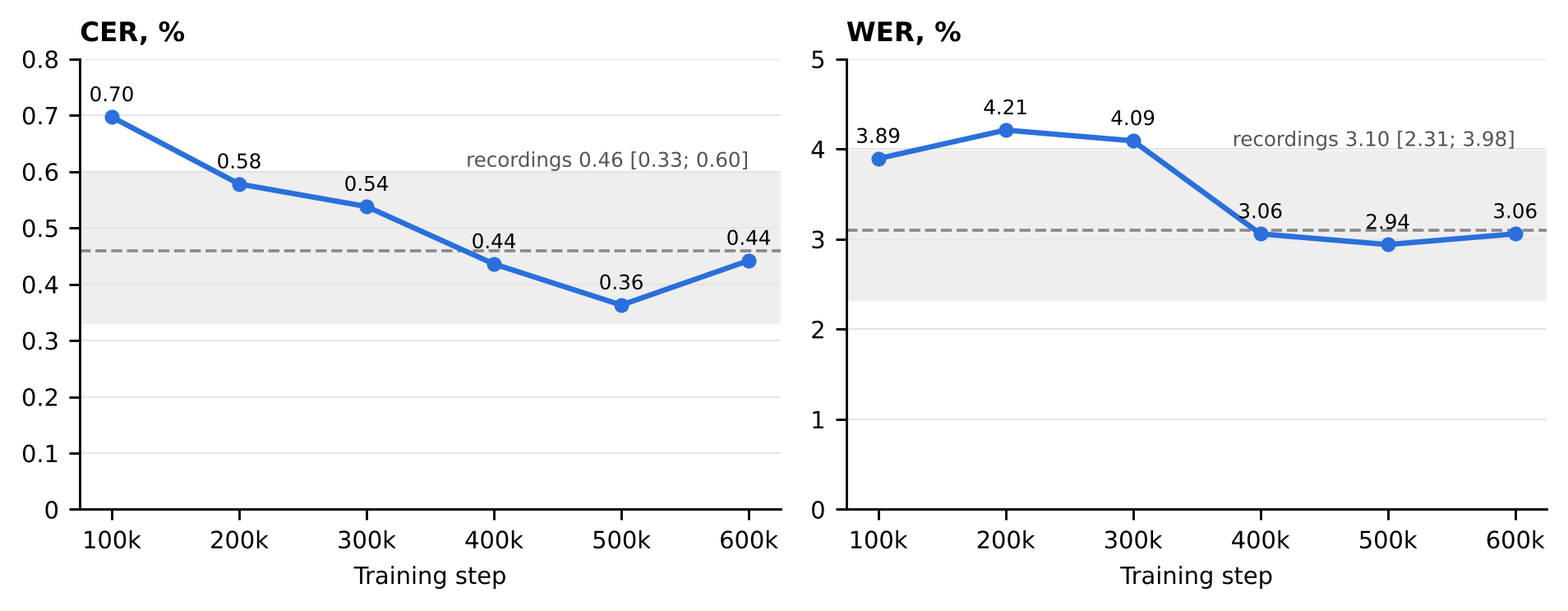}
\caption{CER and WER versus training steps. Dashed line and band: recordings and their 95\% confidence interval.}
\label{fig:ckpt}
\end{figure}

Table~\ref{tab:ckpt} and Fig.~\ref{fig:ckpt} show the checkpoints. During the first 300k steps the CER falls while the
WER stays at 3.9--4.2\%. From 400k steps both measures lie inside the confidence interval of the recordings and stay
there. SIM remains between 0.973 and 0.976, UTMOS rises from 3.11 to 3.33, and the RTF of the model alone is
0.0035--0.0037.

\begin{table}[t]
\centering
\caption{Checkpoints with $\sdp = 0$ on 200 test segments.}
\label{tab:ckpt}
\begin{tabular}{lccccc}
\toprule
System & CER (\%) & WER (\%) & SIM & UTMOS & RTF \\
\midrule
Recordings & 0.46 & 3.10 & 0.957$^{a}$ & 3.47 & -- \\
100k steps & 0.70 & 3.89 & 0.973 & 3.11 & 0.0037 \\
200k steps & 0.58 & 4.21 & 0.974 & 3.24 & 0.0036 \\
300k steps & 0.54 & 4.09 & 0.976 & 3.32 & 0.0037 \\
400k steps & 0.44 & 3.06 & 0.973 & 3.27 & 0.0037 \\
500k steps & 0.36 & 2.94 & 0.975 & 3.36 & 0.0035 \\
600k steps & 0.44 & 3.06 & 0.974 & 3.33 & 0.0036 \\
\bottomrule
\multicolumn{6}{l}{\footnotesize $^{a}$ Recordings are compared with another recording of the speaker.}
\end{tabular}
\end{table}

Table~\ref{tab:sig} gives the paired differences. The 600k model is indistinguishable from the recordings on both
measures, the last 100k steps change nothing, and only the CER of the 100k model is significantly worse. With
$\sdp = 0.8$ the 600k model reaches CER 0.50\% [0.36, 0.66] and WER 3.58\% [2.67, 4.60]; the WER is 0.52 points higher
than with deterministic durations, which points in the same direction as on FeruzaSpeech, where the difference was 2.05
points and significant \cite{own2026access}.

\begin{table}[t]
\centering
\caption{Paired bootstrap differences (percentage points, 95\% CI). Bold: interval excludes zero.}
\label{tab:sig}
\begin{tabular}{lcc}
\toprule
Comparison & $\Delta$CER & $\Delta$WER \\
\midrule
600k ($\sdp = 0$) $-$ recordings & $-0.02$ [$-0.19$, $+0.15$] & $-0.04$ [$-0.96$, $+0.92$] \\
500k $-$ 600k & $-0.08$ [$-0.21$, $+0.05$] & $-0.12$ [$-0.87$, $+0.59$] \\
600k: $\sdp = 0.8$ $-$ $\sdp = 0$ & $+0.06$ [$-0.07$, $+0.20$] & $+0.52$ [$-0.12$, $+1.14$] \\
100k $-$ 600k & $\mathbf{+0.25}$ [$+0.07$, $+0.45$] & $+0.83$ [$-0.12$, $+1.84$] \\
\bottomrule
\end{tabular}
\end{table}

\textbf{Errors.} At 600k steps, 47 of 200 sentences contain at least one word error, against 51 for the recordings.
Most errors stem from spelling conventions rather than synthesis: compounds written jointly or separately
(\textit{sovuqqon} vs.\ \textit{sovuq qon}, \textit{o\textquoteleft tolmas} vs.\ \textit{o\textquoteleft ta olmas})
and Roman numerals in the transcripts (\textit{iv bo\textquoteleft limi}), which also occur for the recordings. Genuine
pronunciation errors are rare (\textit{ming\textquoteleft illadim} $\to$ \textit{yung\textquoteleft illadim}).

\textbf{Speaking rate.} The median ratio of synthesised to recorded duration is 0.90 (range 0.75--1.14). Allowing for
the 0.2~s of padding of the recordings, synthesis is about 7\% faster, which a speaking-rate factor $v \approx 0.93$
compensates.

\subsection{Normaliser}
The normaliser passes 33 unit tests (30 input--output cases and checks of the output alphabet, pauses and long-phrase
splitting) and takes a median of 0.15--0.19~ms per sentence. Table~\ref{tab:norm} shows examples.

\begin{table}[t]
\centering
\caption{Normaliser examples (output shown in old Latin for readability; $\cdot$ = short pause).}
\label{tab:norm}
\small
\begin{tabularx}{\linewidth}{lX}
\toprule
Input & Spoken form \\
\midrule
+998 90 123-45-67 & plyus to\textquoteleft qqiz yuz to\textquoteleft qson sakkiz $\cdot$ to\textquoteleft qson $\cdot$ yuz yigirma uch $\cdot$ qirq besh $\cdot$ oltmish yetti \\
1 245 500 so\textquoteleft mni & bir million ikki yuz qirq besh ming besh yuz so\textquoteleft mni \\
25.12.2026 gacha & ikki ming yigirma oltinchi yil yigirma beshinchi dekabrgacha \\
9:00--18:00 & to\textquoteleft qqizdan o\textquoteleft n sakkizgacha \\
Tasdiqlash kodi 0739 & tasdiqlash kodi nol yetti uch to\textquoteleft qqiz \\
XXI asr; 23,5\% & yigirma birinchi asr; yigirma uch butun o\textquoteleft ndan besh foiz \\
\bottomrule
\end{tabularx}
\end{table}

\subsection{Latency and throughput}
\label{sec:latency}
Twelve typical call-centre prompts were synthesised three times each at 8~kHz with the cache disabled
(Table~\ref{tab:lat}). On the GPU the first chunk is ready after a median of 13.4~ms; the RTF of 0.010 includes phrase
calls, resampling and normalisation, whereas the model alone runs at 0.0036. On the CPU synthesis is still about nine
times faster than real time, but the first chunk takes 0.2--0.5~s. A cache hit returns in under 1~ms on both.

\begin{table}[t]
\centering
\caption{Latency at 8~kHz, cache disabled (12 prompts $\times$ 3).}
\label{tab:lat}
\begin{tabular}{lcccc}
\toprule
Device & TTFA median / p95 (ms) & Full prompt (ms) & RTF & Cache hit (ms) \\
\midrule
GPU, RTX 5090 & 13.4 / 27.6 & 33.6 & 0.010 & 0.79 \\
CPU, 4 threads & 225.4 / 685.1 & 745.7 & 0.13 & 0.96 \\
CPU, 8 threads & 197.4 / 483.6 & 625.5 & 0.11 & 0.96 \\
\bottomrule
\end{tabular}
\end{table}

Table~\ref{tab:load} shows the HTTP server under $n$ closed-loop clients. Throughput saturates at
$C \approx 91$--$121$~s of audio per second, below the model-only bound $1/\rho \approx 278$, because phrases are served
one at a time and HTTP, resampling and normalisation add overhead. The mean response time implied by
Eq.~\eqref{eq:irtl} exceeds the measured median, as expected for a right-skewed distribution. For the required $N = 20$
concurrent calls, Eq.~\eqref{eq:util} with the lowest measured capacity gives $U \le 20/91 = 0.22$ even if the bot
spoke continuously.

\begin{table}[t]
\centering
\caption{HTTP server on the GPU with $n$ closed-loop clients (cache disabled).}
\label{tab:load}
\small
\setlength{\tabcolsep}{4pt}
\begin{tabular}{@{}rccccc@{}}
\toprule
$n$ & TTFB med. / p95 (ms) & Median resp.\ (ms) & $\bar R = n/X$ (ms) & $X$ (req/s) & Audio (s/s) \\
\midrule
1 & 16.4 / 33.0 & 40.3 & 48.7 & 20.5 & 120.7 \\
4 & 83.4 / 94.2 & 176.9 & 221 & 18.1 & 106.3 \\
16 & 339.0 / 450.5 & 733.5 & 967 & 16.6 & 97.2 \\
32 & 458.0 / 794.3 & 1461.8 & 2067 & 15.5 & 90.9 \\
\bottomrule
\end{tabular}
\end{table}

The $\mu$-law encoder produced byte-identical output to the CPython reference implementation on $4 \times 100{,}000$
random samples. Through \texttt{mod\_http\_cache}, FreeSWITCH plays the WAV file after it has been downloaded, so the
caller hears a sentence after the full synthesis time, about 35--40~ms on the GPU.

% =====================================================================
\section{Discussion}
On this corpus VITS trained from scratch matched its recordings in ASR intelligibility, whereas on FeruzaSpeech, with a
similar amount of data and more steps, it did not (Table~\ref{tab:compare}). The test sets differ, so only the gap to
each model's own recordings is comparable. Three explanations are plausible and should be tested separately. Reading
without punctuation may produce more uniform prosody. Segmentation at pauses yields short units without internal
pauses, which simplifies duration prediction and alignment; the FeruzaSpeech model, by contrast, produced pauses longer
than 0.8~s at synthesis time. Finally, the recordings of this corpus are easier for the recogniser (CER 0.46\% versus
1.05\%), which indicates cleaner audio or simpler test texts.

\begin{table}[t]
\centering
\caption{VITS on two corpora (different test sets).}
\label{tab:compare}
\begin{tabular}{lcc}
\toprule
 & FeruzaSpeech \cite{own2026access} & This corpus \\
\midrule
Training data & 29.95 h & 25.67 h \\
Steps & 804,189 & 600,000 \\
Recordings CER / WER (\%) & 1.05 / 6.76 & 0.46 / 3.10 \\
Synthesis ($\sdp = 0$) CER / WER (\%) & 1.83 / 8.70 & 0.44 / 3.06 \\
$\Delta$WER to recordings (points) & $+1.94$ [$+0.99$, $+2.91$] & $-0.04$ [$-0.96$, $+0.92$] \\
\bottomrule
\end{tabular}
\end{table}

For practitioners, about 26~h of consistent single-speaker reading are enough to train an organisation-owned voice from
scratch, without a pre-trained model and its licence. The training budget can be capped at about 400k steps for data of
this size. Deterministic durations should be preferred: they are at least as intelligible and they make the synthesis
map a function, which enables caching.

% =====================================================================
\section{Limitations}
(i) One speaker and one reading style. (ii) The 200 test segments come from 11 texts; utterance-level bootstrap treats
them as independent and yields slightly narrow intervals. (iii) The training data of the recogniser are not fully
documented. (iv) No listening-test results are reported; naturalness is estimated only by UTMOS, which is unreliable for Uzbek
\cite{own2026access}, and there is no human measure of intelligibility.
(v) No other architecture was trained on this corpus. (vi) Intelligibility over the 8~kHz $\mu$-law channel was not
measured here; it is the subject of a follow-up study in preparation. (vii) Latency was measured with closed-loop clients on the same machine as the server, not with live call
traffic.

\section{Conclusion}
A VITS model trained from scratch on a punctuation-free, pause-segmented 25.67-hour corpus in the 2026 Uzbek Latin
alphabet reaches the ASR intelligibility of its recordings (CER 0.44\%, WER 3.06\%). Combined with a spoken-form
normaliser whose phrases match the training segmentation and with deterministic, cached phrase synthesis, it delivers
the first audio chunk in 13.4~ms on a GPU and serves the required 20 concurrent calls at a utilisation of at most 0.22.
Future work includes a listening test over the telephone channel, a human intelligibility test, cluster bootstrap over texts, data-size experiments
on this corpus and comparisons with other architectures. A follow-up study adapts the model to the telephone channel.
It trains a native 8~kHz model with a differentiable telephone-channel operator in the training losses, replaces the
decoder with a lighter multi-band iSTFT decoder and decodes in chunks to bound the time to first audio under load.

\section*{Author Contributions}
I.~Kh.: conceptualisation, methodology, software, investigation, formal analysis, data curation, writing (original
draft). M.~O.: conceptualisation, supervision, validation, writing (review and editing). M.~A.: data curation,
validation, resources, writing (review and editing). M.~M.: conceptualisation, supervision, project administration,
resources, writing (review and editing). All authors read and approved the final manuscript.

\section*{Ethics Statement}
The speech corpus was recorded by one of the authors (M.~A.), a professional speaker, who gave written informed consent,
free of charge, to Tashkent University of Information Technologies named after Muhammad al-Khwarizmi for the use of the
recordings and of the models trained on them for research and in a call-centre service, and for the publication of her
name as an author and of aggregate results; no recordings or synthetic speech are published. No experiments with other
human participants are reported in this paper.

\section*{Data Availability}
The speech corpus and the trained model are used under the speaker's written consent, which does not permit their
publication; they cannot be shared. The source code of the spoken-form normaliser, the alphabet converter, the training scripts and the
serving system will be made publicly available upon publication.

\section*{Conflict of Interest}
The authors declare no conflict of interest. M.~A. is employed by the Ministry of Digital Technologies of the Republic of Uzbekistan; the Ministry had no role in the design of the study, the analysis of the data, the writing of the manuscript or the decision to publish. M.~A. receives no fees or royalties for the use of her voice.

\bibliographystyle{unsrtnat}
\bibliography{refs}
\end{document}